\documentclass[10pt,twocolumn,letterpaper]{article}
\usepackage[T1]{fontenc}
\usepackage[utf8]{inputenc}
\usepackage{cvpr}      %

\usepackage{tabularx,array}
\newcommand{\pmv}[2]{\ensuremath{#1\,\pm\,#2}}
\newcommand{\eneg}{e_{\mathrm{neg}}}

\definecolor{supptodocolor}{HTML}{A61B29}
\newcommand{\supptodo}[2][]{\par\smallskip\noindent{\color{supptodocolor}\textbf{TODO #1:} #2}\par\smallskip}

\usepackage{float}

\definecolor{revkfcolor}{HTML}{0072B2} %
\definecolor{revkpcolor}{HTML}{8E44AD} %
\definecolor{revdzcolor}{HTML}{008060} %
\definecolor{revkbcolor}{HTML}{C65D00} %

\definecolor{cvprblue}{rgb}{0.21,0.49,0.74}
\usepackage[pagebackref,breaklinks,colorlinks,allcolors=cvprblue]{hyperref}

\def\confName{CVPR}
\def\confYear{2027}

\title{NegSplit: Learning to Match and Exclude for Negation-Aware Image–Text Matching}

\author{%
Kacper~Bujak \quad Kamil~Piętak \quad
Dominik~Żurek \quad Kamil~Faber\\
Faculty of Computer Science\\
AGH University of Krakow, Poland\\
{\small\ttfamily
\{kbujak,kpietak,dzurek,kfaber\}@agh.edu.pl}
}

\begin{document}
\maketitle

\begin{abstract}
Image--text models such as CLIP recognize the general content of a caption but struggle with conditions specifying what must be absent. This limitations makes it difficult to distinguish a correct match from an image that also contains an excluded object. Recent methods improve negation handling by adapting encoders, correcting text representations, or explicitly penalizing excluded content.
We investigate whether jointly adapting matching and exclusion representations can support effective negation-aware matching without predefined exclusion-embedding targets, while keeping candidate scoring efficient.
To this end, we introduce NegSplit, a compact adapter that learns complementary matching and exclusion representations from frozen CLIP features. Its score combines similarity to the complete caption with a gated, thresholded penalty for evidence of excluded content. Training requires no target embedding naming the excluded concept, and inference requires no external query parser. All adapter outputs are computed once per caption and reused across images, enabling the same score to serve multiple-choice matching and retrieval with two inner products per candidate. NegSplit achieves the highest mean overall accuracy among the compared methods on NegBench-COCO and NegBench-VOC.
\end{abstract}

\section{Introduction}
\label{sec:intro}
Image--text models such as CLIP~\cite{radford2021clip} support a wide variety of tasks ranging from retrieving images with natural language queries~\cite{jia2021scaling} to selecting captions that describe an image~\cite{peng2024synthesize}. Successful matching requires attention to the conditions expressed in a description, including what should be absent. For example, the query ``a cat without a dog'' requires a cat to be present and a dog to be absent, so an image containing both objects is an incorrect match. However, CLIP-based models often struggle to distinguish affirmative and negated descriptions~\cite{alhamoud2025negbench}, making these conditions difficult to enforce in caption selection and image retrieval.

\begin{figure}[t]
    \centering
    \includegraphics[width=\columnwidth]{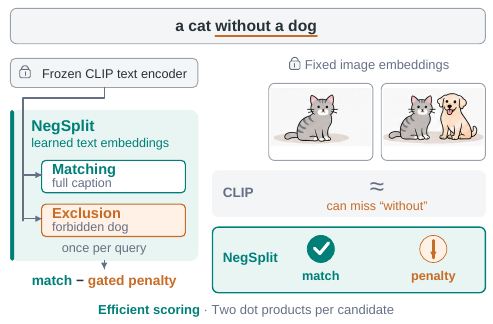}
    \caption{CLIP can overlook ``without'' and match ``a cat without a dog'' to an image containing both. NegSplit makes exclusion explicit, jointly learning matching and exclusion text embeddings to penalize excluded content while keeping CLIP frozen and image embeddings unchanged.}
    \label{fig:placeholder}
\end{figure}

Recent work improves negation handling by adapting encoders~\cite{singh2025conclip,alhamoud2025negbench}, correcting frozen representations~\cite{lu2026peakpatch}, or explicitly penalizing evidence for excluded content~\cite{xiao2026clipglasses}.
Among methods that keep the encoders frozen, PeakPatch learns text representation corrections from intermediate CLIP features and supplements them with a candidate-dependent score correction network (SCN) for multiple-choice matching~\cite{lu2026peakpatch}.
CLIPGlasses trains an exclusion representation using embeddings of prompts naming the negated object, and predicts the penalty strength separately for each image--text pair~\cite{xiao2026clipglasses}.
PeakPatch's SCN path for multiple-choice matching and CLIPGlasses require neural computation for every candidate pair. PeakPatch's ordinary retrieval path uses its embedding correction without SCN. Such distinction motivates keeping candidate scoring inexpensive while using the same score for matching and retrieval.
This raises a question: can matching and exclusion representations be learned jointly through image–text matching objectives, without predefined exclusion embedding targets, while retaining inexpensive candidate scoring?

We introduce \textbf{NegSplit}, a compact CLIP adapter that addresses both aspects through a structured learned scoring function. NegSplit jointly learns a correction to the full-query matching embedding and a separate exclusion representation through contrastive and multiple-choice matching objectives, without predefined exclusion-embedding targets. A continuous query-dependent gate scales both the matching correction and a rectified exclusion penalty with a learned similarity threshold. All adapter outputs are computed once per query and reused across images, requiring only two inner products and scalar operations per candidate.

Our experimental study examines NegSplit's effectiveness and the role of its scoring design. We evaluate affirmative, negative, and hybrid multiple-choice questions (MCQ) matching on the COCO~\cite{lin2014coco} and VOC~\cite{everingham2010voc} datasets, where NegSplit achieves the highest mean overall accuracy among the compared methods.

\paragraph{Contributions.}
In summary, we make three contributions:
\begin{enumerate}
\item \textbf{Joint learning of matching and exclusion representations.} NegSplit learns complementary matching and exclusion representations from frozen CLIP features. The exclusion representation is optimized through image–text matching objectives, without predefined target embeddings of negated concepts or inference-time concept parsing.
\item \textbf{Query-only adapter computation.} The matching correction, exclusion representation, and negation gate depend only on the query. Reusing these outputs across candidates enables image-dependent exclusion through two inner products and scalar operations, without pairwise neural-network evaluation.
\item \textbf{Empirical evaluation of effectiveness and scoring design.} NegSplit achieves the highest reported mean overall accuracy on NegBench-COCO and NegBench-VOC multiple-choice matching. Under matched training conditions, it achieves accuracy close to a generic pairwise neural scorer at substantially lower candidate-scoring cost.
\end{enumerate}

\section{Related Work}
\label{sec:related}

{\color{black}
\paragraph{Problem and benchmarks.}
Contrastive dual encoders such as CLIP~\cite{radford2021clip} capture the general meaning of captions but struggle with fine-grained semantics~\cite{yuksekgonul2023bow,vlchecklist}. Compositionality benchmarks expose difficulties in matching images to descriptions that combine the same concepts differently~\cite{thrush2022winoground,ma2023crepe,parcalabescu-etal-2022-valse,hsieh2023sugarcrepe}. Negation is particularly challenging because models must distinguish mentioned objects or attributes from those asserted to be absent~\cite{quantmeyer2024how}. An image containing a cat and a dog satisfies ``a cat with a dog'' but violates ``a cat without a dog''. As a result, matching requires distinguishing affirmed from excluded content. Although negation can produce hard-negative captions, it poses a distinct challenge compared to compositional changes to objects, attributes, or relations that do not express negation.
CC-Neg evaluates this capability by pairing valid captions with incorrect negated alternatives~\cite{singh2025conclip}, while NegBench evaluates multiple-choice matching and retrieval with negated queries~\cite{alhamoud2025negbench}. In NegBench's COCO~\cite{lin2014coco} and VOC~\cite{everingham2010voc} multiple-choice protocols, models select the highest-scoring description from four options, exactly one of which is correct. Questions are grouped by the correct answer: affirmative descriptions specify presence, negative descriptions specify absence, and hybrid descriptions combine both.

\paragraph{Encoder adaptation.}
Several approaches improve negation handling by adapting pretrained encoders with negation-aware objectives. CoN-CLIP introduces negated caption distractors into contrastive training~\cite{singh2025conclip}, while NegationCLIP fine-tunes the text encoder on negation-inclusive descriptions generated using language and multimodal language models~\cite{park2025negationclip}. NegBench investigates fine-tuning baseline CLIP and NegCLIP using synthetic caption and multiple-choice data~\cite{alhamoud2025negbench}. These methods demonstrate the value of explicitly supervising distinctions between correct and incorrect negated descriptions.

Approaches such as NEAT investigate more targeted updates; for example, updating normalization parameters using unlabeled data at test time and evaluating the transfer of the adapted model to unseen tasks~\cite{han2026neat}.
It is noteworthy that encoder adaptation encompasses different supervision requirements and deployment settings, rather than a single large-scale fine-tuning strategy. These differences must be considered when comparing accuracy and computational cost.

\paragraph{Frozen-encoder adaptation.}
Frozen-encoder adaptation modifies representations or similarity scores while preserving pretrained encoder weights~\cite{zhou2022learning}. CLIP-Adapter learns residual feature updates for few-shot classification~\cite{gao2024clipadapter}.

Learned adaptation can also operate at the representation and score levels. PeakPatch~\cite{lu2026peakpatch} extracts information from frozen intermediate text features through an Embedding Correction Network, which predicts a residual adjustment to the final text embedding. A complementary Score Correction Network predicts a candidate-dependent adjustment for multiple-choice matching, while retrieval uses the corrected embeddings alone~\cite{lu2026peakpatch}.
DCSM instead retains text-token and image-patch features, constructing dense similarity maps that a lightweight convolutional network converts into matching scores~\cite{kang2025ideal}. These approaches illustrate different ways to allocate computation between query processing and candidate comparison: representation correction supports simple similarity evaluation, while learned pairwise scorers introduce richer interactions at an additional cost for each image--text pair.

\paragraph{Explicit exclusion.}
Exclusion-based methods separate desired and undesired content when constructing representations or matching scores.
The method proposed in~\cite{prachi2025exclusion} learns sparse image and text representations and uses concept-associated dimensions to answer explicit exclusion queries of the form ``A but not B.''
LCSE uses a language model to parse concepts and logical operators, combines calibrated concept evidence through explicit constraint rules, and edits the original similarity score~\cite{alshehri2026similarity}.
CLIPGlasses~\cite{xiao2026clipglasses} preserves the original CLIP similarity as its base matching score and learns an exclusion representation through a Lens module supervised using embeddings of prompts naming the negated object. A Frame module predicts penalty strength from each image--text pair. The score subtracts a rectified exclusion-similarity penalty, activated at inference by a hard decision from a text-based negation classifier. Training includes a final stage that jointly optimizes Lens and Frame.}

These approaches implement exclusion through concept-associated dimension selection, explicit logical constraints, or a similarity penalty.

\paragraph{Research gap and our contribution.}
PeakPatch establishes learned correction of the matching representation but uses pair-dependent neural scoring for multiple-choice matching~\cite{lu2026peakpatch}. CLIPGlasses learns explicit exclusion while retaining the original matching representation, using concept-embedding supervision and pair-dependent penalty scaling~\cite{xiao2026clipglasses}. These approaches motivate a complementary question: can both matching and exclusion representations be adapted jointly through matching objectives, without predefined exclusion-embedding targets, while keeping all adapter computation independent of the candidate image? NegSplit investigates this combination. Its query-only representations and coefficients retain image-dependent exclusion through two similarities, enabling the same structured score for matching and retrieval.

\section{Method}
\label{sec:method}
NegSplit adds a compact trainable text adapter to frozen CLIP, as presented in Figure 2. The adapter combines intermediate text features (part a) to produce complementary matching and exclusion representations (part b). The matching branch refines CLIP’s text embedding for the complete query, including negation, while the exclusion branch learns a reference for content the query rules out. A learned negation gate scales both the matching correction and the exclusion penalty.

For each candidate image (part c), the score combines similarity to the matching representation with a penalty for alignment with the exclusion representation. The penalty activates when exclusion similarity exceeds a learned threshold, with its magnitude controlled by the gate and a learned global strength.  For ``a cat without a dog,'' this allows evidence of a dog to reduce the score, as illustrated in the figure.

All adapter outputs are computed once per query and reused across candidate images. With cached image embeddings, each comparison requires two inner products and scalar operations. We train the adapter and scoring parameters jointly while keeping both CLIP encoders frozen.

\begin{figure*}[t]
    \centering
    \includegraphics[width=\linewidth]{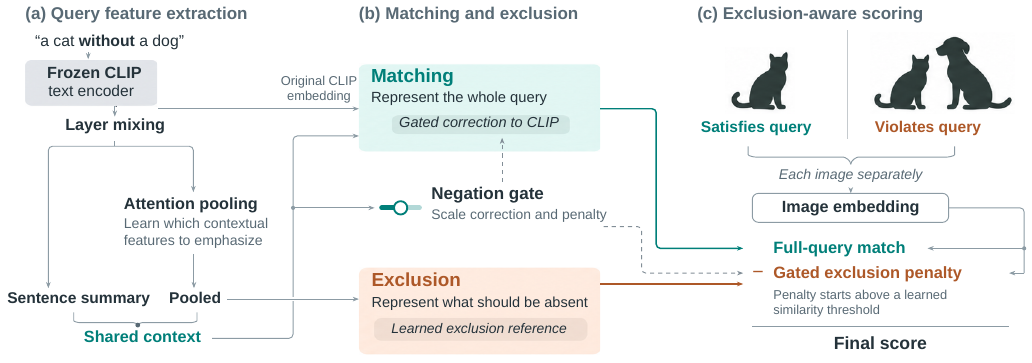}
    \caption{\textbf{NegSplit separates full-query matching from exclusion of unwanted content.} (a) The adapter mixes intermediate features from frozen CLIP and pools contextual token features with learned attention, complementing a separate sentence summary. (b) The joined summaries inform matching and negation gating, while the pooled summary alone produces the exclusion reference. The gate scales both the correction to CLIP’s text embedding and the exclusion penalty. (a--b) Query representations and the gate are computed once per query. (c) Each candidate image embedding is compared with the matching and exclusion representations; scoring subtracts a gated penalty when exclusion similarity exceeds a learned threshold.}
    \label{fig:negsplit-method}
\end{figure*}

\subsection{Problem Formulation}
\label{sec:method-overview}
Given an image $I$ and a text query $T$, we learn a compatibility score $s(I,T)$ for ranking images or selecting a caption from a set of alternatives. A query may specify both desired and unwanted content. For example, ``a cat without a dog'' requires a cat to be present and a dog to be absent. An image containing both objects violates the query despite matching both nouns.

Let $f_I$ and $f_T$ be the frozen CLIP image and text encoders, respectively. Their normalized output embeddings are
\begin{equation*}
\begin{aligned}
v_I &= \operatorname{norm}(f_I(I)),\\
e_{\mathrm{CLIP}}(T) &= \operatorname{norm}(f_T(T)),
\end{aligned}
\end{equation*}
where $\operatorname{norm}(x)= \frac{x}{\|x\|_2}$ and both embeddings lie in $\mathbb{R}^d$. CLIP scores the pair by the inner product $v_I^\top e_{\mathrm{CLIP}}(T)$, which equals cosine similarity because both embeddings are normalized.

\subsection{Query Feature Extraction}
\label{sec:method-features}
To link negation to the undesired concept, the adapter needs information about how words are used together. For example, ``a cat without a dog'' and ``a dog without a cat'' mention the same objects but impose different requirements.
PeakPatch's analysis of CLIP ViT-B/32 shows that intermediate layers distinguish affirmative and negated text more clearly than the final layers~\citep{lu2026peakpatch}. We therefore read CLIP's intermediate features for each token and learn how to combine them. We use layers 6 and 8, corresponding to the earlier anchor and compositional peak identified by PeakPatch.  We learn a weighted mixture of these
features before pooling.

\paragraph{Layer mixing.}
Let $H^{(\ell)}(T)\in\mathbb{R}^{L\times m}$ denote the token features at layer $\ell$, where $L$ is the padded sequence length and $m$ is the hidden width. Two trainable scalars determine mixing weights shared across queries and token positions:
\begin{equation*}
(w_6,w_8)=\operatorname{softmax}(a_6,a_8).
\end{equation*}
 We take a weighted average of corresponding token features and normalize it:
\begin{equation}
\label{eq:layer-mixing}
X(T)=\operatorname{LN}_{a}\!\left(w_6H^{(6)}(T)+w_8H^{(8)}(T)\right).
\end{equation}
The resulting matrix $X(T)\in\mathbb{R}^{L\times m}$ contains one mixed feature vector per token.
We normalize each token using a trainable LayerNorm normalization $\operatorname{LN}_{a}$ warm-started from CLIP's final LayerNorm.

\paragraph{Attention pooling.}
We summarize the query using a learned weighted average of the mixed token features. Each feature captures contextual information, and the attention weights determine how strongly it contributes to the pooled summary.

First, we assign an attention score to each mixed token feature $X_j(T)\in\mathbb{R}^m$:
\begin{equation*}
u_j(T)=\frac{q^\top KX_j(T)}{\sqrt{m}},
\end{equation*}
where $K\in\mathbb{R}^{m\times m}$ and $q\in\mathbb{R}^{m}$ are trainable parameters shared across queries.

We obtain attention weights $\alpha_j(T)$ by applying softmax to the scores $u_j(T)$ over $\mathcal V(T)$, the positions from the start-of-text token through the end-of-text (EOT) token.

Finally, we combine the token features using these weights:
\begin{equation}
\label{eq:attention-pooling}
h_{\mathrm{neg}}(T)=
\sum_{j\in\mathcal V(T)}\alpha_j(T)X_j(T)
\in\mathbb{R}^m.
\end{equation}
The matching and gate-supervision losses in Section~\ref{sec:method-training} jointly train $q$ and $K$, allowing the model to learn which contextual features to emphasize without token-level attention supervision.

\paragraph{Shared context.}
We concatenate the mixed EOT feature $X_{\mathrm{EOT}}(T)$, which summarizes the sentence, with the attention-pooled feature $h_{\mathrm{neg}}(T)$ to form a shared context:
\begin{equation*}
c(T)=[X_{\mathrm{EOT}}(T);h_{\mathrm{neg}}(T)]
\in\mathbb{R}^{2m}.
\end{equation*}
The matching and gate branches use $c(T)$, while the exclusion branch uses $h_{\mathrm{neg}}(T)$ directly. The next subsection describes how these features produce the gate and embeddings used for scoring.

\subsection{Matching, Exclusion, and Negation Gate}
\label{sec:method-adaptation}

From the features defined above, the adapter predicts a negation gate, a matching correction branch, and an exclusion embedding branch. These branches determine how to adjust the query representation and penalize visual content denied by the query.

\paragraph{Negation gate.}
A multilayer perceptron (MLP) $g_p$ reads the shared context and predicts whether the query contains negation:
\begin{equation}
\label{eq:gate}
p(T)=\sigma(g_p(c(T))),
\end{equation}
where $\sigma$ is the sigmoid function. Training encourages high gate values for queries containing negation and low values for affirmative queries (see Section~\ref{sec:method-training}). The gate scales both the matching correction and the exclusion penalty.

\paragraph{Matching.}
The matching branch learns to adjust CLIP's original text embedding so that image comparison better accounts for the complete query, including negation. An MLP $g_{\Delta}$ reads the shared context and predicts a correction vector:
\begin{equation}
\label{eq:adapter-heads}
\Delta(T)=g_{\Delta}(c(T))\in\mathbb{R}^d.
\end{equation}
We scale this correction by the gate, add it to the original embedding, and normalize:
\begin{equation}
\label{eq:matching}
e_{\mathrm{match}}(T) = \operatorname{norm}\!\big(e_{\mathrm{CLIP}}(T) + p(T)\Delta(T)\big).
\end{equation}
For ``a cat without a dog,'' this embedding is trained to represent the complete requirement of a cat's presence and a dog's absence.

\paragraph{Exclusion.}
The exclusion branch learns a reference embedding for visual content ruled out by the query. For ``a cat without a dog,'' its intended role is to identify evidence of a dog so that dog-containing images can receive a penalty. We obtain this embedding by projecting and normalizing the pooled summary:
\begin{equation}
\label{eq:exclusion}
e_{\mathrm{neg}}(T)=
\operatorname{norm}\!\left(P_{\mathrm{neg}}h_{\mathrm{neg}}(T)\right),
\end{equation}
where $P_{\mathrm{neg}}\in\mathbb{R}^{d\times m}$ is a trainable projection warm-started from CLIP's text projection. The scoring rule in Section~\ref{sec:method-scoring} compares each image embedding with $e_{\mathrm{neg}}(T)$ and penalizes sufficiently high similarity.

Unlike direct supervision with embeddings of negated concepts, the exclusion branch receives no concept-level embedding targets. Its representation is shaped by the joint matching objectives through the final score, providing a learned exclusion signal.

\subsection{Exclusion-Aware Scoring}
\label{sec:method-scoring}
Consider the queries ``a cat'' and ``a cat without a dog.'' An image containing both a cat and a dog satisfies the first query but violates the second. Therefore, the presence of a dog should count against the image only when the query explicitly rules it out.

NegSplit captures this distinction by combining a matching score for the complete query with a penalty for similarity to its exclusion embedding. The textual negation gate controls how strongly this penalty is applied: for ``a cat,'' the gate is trained to suppress exclusion, whereas for ``a cat without a dog,'' it allows evidence of a dog to reduce the score. The resulting score is
\begin{equation}
\label{eq:score}
\begin{aligned}
s(I,T)&=v_I^\top e_{\mathrm{match}}(T)\\
&\quad-\beta p(T)\max\!\left(0,v_I^\top e_{\mathrm{neg}}(T)-\tau\right).
\end{aligned}
\end{equation}
The first inner product measures compatibility with the complete query. The exclusion penalty is zero when
$v_I^\top e_{\mathrm{neg}}(T)\leq\tau$ and increases linearly above this threshold. Its magnitude is scaled by the query's negation gate $p(T)$ and the positive strength $\beta=\exp(b)$.
Both $b$ and $\tau$ are trainable scalars shared across all queries and images. Although the gate depends only on the query, exclusion similarity depends on the candidate image, allowing the same query to produce different penalties for different candidates.
Rectification and the positive strength ensure that exclusion can only lower the matching score. Exclusion similarity is a learned scoring signal, not a calibrated probability of object presence. As $p(T)$ approaches zero, both the matching correction and the exclusion penalty vanish, recovering frozen CLIP scoring in the limit.

\paragraph{Computation across candidates.}
The adapter computes $e_{\mathrm{match}}(T)$, $e_{\mathrm{neg}}(T)$, and $p(T)$ once per query. Each candidate then requires two $d$-dimensional inner products and scalar operations, giving $O(Nd)$ scoring cost for a gallery of $N$ cached images. No learned neural network is evaluated separately for each image--text pair.

\subsection{Training Data and Objectives}
\label{sec:method-training}
We train the adapter and scoring parameters jointly with contrastive and multiple-choice matching losses,  together with a loss for detecting textual negation. Both CLIP encoders remain frozen.

\paragraph{Training examples.}
Each training row contains an image and seven descriptions: an original caption $T_i^o$, a caption with a true negation $T_i^t$, a caption with a false negation $T_i^f$, and four multiple-choice options. The contrastive captions $T_i^t$ and $T_i^f$ combine the original caption with a negation clause. The MCQ options can instead be short descriptions of presence or absence. Object negations are designated true when they deny a category absent from COCO annotations~\cite{lin2014coco}, and false when they deny an annotated category. For example, for an image annotated with a cat and no dog, ``no dog'' is designated true and ``no cat'' false.

Absent object categories are sampled from categories that frequently co-occur with annotated objects in the image, excluding categories annotated as present. The generated descriptions also include action negations. Validation uses separate images and sentence templates not used during training. Full dataset construction details are provided in the supplementary material.

\paragraph{Contrastive matching.}
Each of the $B$ training rows contributes three captions: original $T_i^o$, true-negation $T_i^t$, and false-negation $T_i^f$. We score each image against all $3B$ captions. Then, we scale scores by a fixed factor of 100 before softmax, corresponding to a temperature of 0.01, to sharpen the distribution over candidate matches, allowing small score differences to produce more distinct training probabilities. We average three cross-entropy terms:
\begin{equation}
\label{eq:contrastive-loss}
\mathcal L_{\mathrm{NCE}}=\frac{1}{3}\left(
\mathcal L_{I\to o}+\mathcal L_{I\to t}+\mathcal L_{T\to I}\right).
\end{equation}
The first two terms retrieve each image's original and true-negation captions, respectively. Since both are valid, we exclude the paired true-negation caption when the original is the target, and vice versa. False-negation captions remain distractors, although their invalidity is established only for their source image. The third term averages text-to-image cross-entropy over original and true-negation captions, each retrieving its paired image among the $B$ images; false-negation captions are not used as text queries.

Each query has a single assigned target, so other semantically valid matches in the batch can act as negatives.
Supplementary material discusses this ambiguity and the unresolved sampling details.

\paragraph{Multiple-choice matching.}
For each image $I_i$, we train the model to select the correct description from four options $Q_{i1},\ldots,Q_{i4}$. Let $k_i$ denote the correct option and $z_{ik}=100s(I_i,Q_{ik})$ its scaled matching logits (following the scaling logic from above). We minimize the cross-entropy:
\begin{equation}
\label{eq:mcq-loss}
\mathcal L_{\mathrm{MCQ}}=-\frac1B\sum_{i=1}^{B}\log
\frac{\exp(z_{ik_i})}{\sum_{k=1}^{4}\exp(z_{ik})}.
\end{equation}
The distractors encourage the model to distinguish descriptions that differ in their presence or absence claims. Both matching losses use the complete score in Eq.~\eqref{eq:score}, training matching and exclusion jointly.

\paragraph{Gate supervision.}
We train the gate to detect whether a description contains negation, independently of whether it matches the image. Let $T_{ir}$ denote the $r$-th description in training row $i$. The data generator assigns $y_{ir}=1$ for descriptions containing negation and $0$ otherwise.
With $p_{ir}=p(T_{ir})$, we average binary cross-entropy over all seven descriptions in each of the $B$ rows:
\begin{equation}
\label{eq:gate-loss}
\mathcal L_p=-\frac1{7B}\sum_{i=1}^{B}\sum_{r=1}^{7}
\big[y_{ir}\log p_{ir}+(1-y_{ir})\log(1-p_{ir})\big]
\end{equation}
This encourages high gate values for negated descriptions and low values for affirmative ones. Image-dependent scoring then determines whether the negated content warrants a penalty.

\paragraph{Joint optimization.}
We optimize all trainable components together using
\begin{equation}
\label{eq:training-loss}
\mathcal L=\mathcal L_{\mathrm{NCE}}+\mathcal L_{\mathrm{MCQ}}+0.5\mathcal L_p.
\end{equation}
The matching losses train the three branches, shared feature processing, and scoring parameters through the final image--text score. The gate loss additionally trains the gate and shared features through $c(T)$. The exclusion branch learns from correct and incorrect image--text matches; no predefined concept embedding is supplied as its target. CLIP remains frozen throughout training.

\begin{table*}[t]
\centering
\caption{\textbf{NegBench multiple-choice accuracy (\%).} Aff., Neg. and Hyb. denote affirmative, negative and hybrid questions; Overall is their question-count-weighted accuracy. NegSplit reports mean $\pm$ SD over four seeds. Bold and underlining mark the highest and second-highest means in each column, respectively. }
\label{tab:main-results}
\begingroup
\fontsize{8}{10}\selectfont
\setlength{\tabcolsep}{2pt}
\renewcommand{\arraystretch}{1.22}
\newsavebox{\negsplitresultstablebox}
\sbox{\negsplitresultstablebox}{%
\begin{tabular}{@{}l@{\hspace{4pt}}cccccccc@{}}
\toprule
Method & \multicolumn{4}{c}{COCO MCQ (\%)} & \multicolumn{4}{c}{VOC MCQ (\%)} \\
\cmidrule(lr){2-5}\cmidrule(lr){6-9}
 & Overall & Aff. & Neg. & Hyb. & Overall & Aff. & Neg. & Hyb. \\
\midrule
Frozen CLIP~\citep{radford2021clip} & $39.26$ & $69.14$ & $6.84$ & $39.21$ & $38.72$ & $82.55$ & $3.35$ & $58.98$ \\
NegCLIP~\citep{yuksekgonul2023bow} & $26.48$ & $47.24$ & $14.76$ & $16.40$ & $31.25$ & $72.58$ & $4.81$ & $43.76$ \\
CoN-CLIP~\citep{singh2025conclip} & $23.91$ & $14.42$ & $33.64$ & $24.45$ & $38.14$ & $24.63$ & $23.01$ & $56.69$ \\
NegationCLIP~\citep{park2025negationclip} & $31.04$ & $43.95$ & $22.41$ & $26.04$ & $42.20$ & $73.31$ & $13.44$ & $60.05$ \\
PeakPatch~\citep{lu2026peakpatch} & $\underline{74.33}$ & $\underline{98.08}$ & $63.21$ & $60.69$ & $65.47$ & $\boldsymbol{99.71}$ & $57.90$ & $62.21$ \\
CLIP + NegFull~\citep{alhamoud2025negbench} & $55.04$ & $72.98$ & $34.06$ & $56.41$ & $60.70$ & $85.19$ & $32.30$ & $80.25$ \\
NegCLIP + NegFull~\citep{alhamoud2025negbench} & $56.81$ & $80.22$ & $27.86$ & $60.09$ & $58.89$ & $90.76$ & $22.30$ & $83.98$ \\
CLIP + NEAT~\citep{han2026neat} & $48.41$ & $64.94$ & $29.30$ & $49.45$ & $55.54$ & $81.09$ & $23.86$ & $77.87$ \\
NegCLIP + NEAT~\citep{han2026neat} & $38.74$ & $52.12$ & $28.45$ & $34.79$ & $49.73$ & $77.13$ & $18.34$ & $71.23$ \\
DCSM~\citep{kang2025ideal} & {$49.68$} & $71.20$ & $6.60$ & $68.00$ & {$43.94$} & $68.50$ & $5.40$ & $73.10$ \\
EC + CLIP~\citep{aggarwal2026seeing} & $72.50$ & $77.80$ & $\underline{64.30}$ & $\boldsymbol{74.80}$ & $\underline{78.60}$ & $96.40$ & $\underline{63.30}$ & $\boldsymbol{87.80}$ \\
\midrule
\textbf{NegSplit (ours)} & $\boldsymbol{78.61\!\pm\!2.00}$ & $\boldsymbol{98.29\!\pm\!0.31}$ & $\boldsymbol{65.00\!\pm\!4.20}$ & $\underline{71.37\!\pm\!2.27}$ & $\boldsymbol{80.09\!\pm\!2.10}$ & $\underline{99.67\!\pm\!0.18}$ & $\boldsymbol{67.55\!\pm\!4.04}$ & $\underline{86.04\!\pm\!1.21}$ \\
\bottomrule
\end{tabular}}
\typeout{MAIN RESULTS TABLE WIDTH: \the\wd\negsplitresultstablebox; LIMIT: \the\linewidth}
\ifdim\wd\negsplitresultstablebox>\linewidth
  \PackageError{negsplitresults}{Compact table exceeds text width}{Reduce column spacing or font size.}
\fi
\usebox{\negsplitresultstablebox}
\endgroup
\end{table*}

\section{Experiments}
\label{sec:experiments}
\subsection{Research Questions}
Our experiments examine NegSplit's matching accuracy, the computational implications of its scoring design, and the contribution of its exclusion penalty:
\begin{enumerate}
\item \textbf{RQ1---Effectiveness.} How does NegSplit compare with existing methods on affirmative, negative, and hybrid multiple-choice matching?
\item \textbf{RQ2---Accuracy--cost tradeoff.} Under matched training, how do NegSplit and a similarly sized pairwise MLP compare in matching accuracy and cached scoring cost?
\item \textbf{RQ3---Contribution of exclusion.} How does applying the exclusion penalty affect matching accuracy when the learned matching representation is held fixed?
\end{enumerate}

\subsection{Setup and Evaluation Protocol}
We use OpenAI CLIP ViT-B/32 with both encoders frozen and train only the adapter and scoring parameters described in Section~\ref{sec:method}. Training uses 232,552 examples generated from the captions and annotations of 116,276 COCO train2017 images using fixed templates, without a language model.

We select the checkpoint with the highest validation MCQ accuracy. Training NegSplit takes approximately one hour on an NVIDIA GeForce RTX 4060 GPU. Further training details appear in supplementary material.

Our primary evaluation uses the NegBench multiple-choice protocols~\cite{alhamoud2025negbench} on COCO~\cite{lin2014coco} and VOC 2007~\cite{everingham2010voc}. Each question requires selecting the correct caption from four options. We report accuracy for affirmative, negative, and hybrid correct answers, with Overall defined as question-count-weighted accuracy across all questions.

It is noteworthy that we discuss LCSE~\citep{alshehri2026similarity} and CLIPGlasses~\citep{xiao2026clipglasses} in related works, but we do not include them in the main table for the following reasons: i) LCSE leverages an external query parser; ii) we could not reproduce the CLIPGlasses results, and no publicly released pretrained checkpoints were available at the time of our evaluation.

\subsection{RQ1: Effectiveness on NegBench Multiple-Choice Matching}
\label{sec:matching-results}
Table~\ref{tab:main-results} presents the results in terms of accuracy on two MCQ benchmarks: COCO and VOC. NegSplit achieves the highest mean overall MCQ accuracy, $78.61\pm2.00$ on COCO and $80.09\pm2.10$ on VOC. Relative to the closest competitor on each dataset, the margins are 4.28 percentage points over PeakPatch on COCO and 1.49 points over EC + CLIP on VOC.

These overall results combine near-ceiling affirmative accuracy with strong negative and hybrid matching. On affirmative questions, NegSplit achieves the highest mean accuracy on COCO (98.29\%, compared with PeakPatch's 98.08\%) and nearly matches PeakPatch on VOC (99.67\% versus 99.71\%). These scores concern affirmative-correct MCQ answer selection rather than general recognition.
On COCO negative questions, NegSplit has slightly higher mean accuracy than PeakPatch and EC + CLIP: 65.00\% versus 63.21\% and 64.30\%, respectively. These margins are small relative to NegSplit's 4.20-percentage-point standard deviation across seeds. On VOC negative questions, the gains are larger: 9.65 percentage points over PeakPatch and 4.25 over EC + CLIP, showing that the advantage extends beyond affirmative questions.
On hybrid questions, NegSplit exceeds PeakPatch by 10.68 percentage points on COCO and 23.83 on VOC, although EC retains higher accuracy on both datasets. Together, these results show strong performance across question types, with the advantage varying by competitor and subset.

NegSplit achieves these results with frozen CLIP and adapter outputs computed once per caption. The matching term rewards caption compatibility, and the exclusion term can penalize evidence for excluded content. These complementary roles are relevant to hybrid descriptions, which require both presence and absence conditions to hold.
NegSplit combines near-ceiling affirmative accuracy with strong negative and hybrid matching, achieving the highest mean aggregate MCQ accuracy on both benchmarks.

NegSplit also improves ordinary and negated retrieval over frozen CLIP. Compared with PeakPatch, it achieves higher overall MCQ accuracy and similar mean negated-retrieval recall, while ordinary retrieval remains lower. These results support a task-dependent advantage in caption discrimination rather than uniform superiority in retrieval. We provide complete results in supplementary material.

\begin{table*}[t]
\centering
\caption{\textbf{Structured versus generic scoring.} MCQ accuracy (\%, mean $\pm$ SD over four paired seeds) under matched training. Scoring time is the median of 20 measurements for 160 queries against 5,000 cached images, excluding the frozen CLIP encoding stage shared by both approaches. The reported hardware is an NVIDIA RTX 4060 GPU.}
\label{tab:structured-vs-generic}
\begingroup
\fontsize{7.5}{9}\selectfont
\setlength{\tabcolsep}{1.5pt}
\renewcommand{\arraystretch}{1.2}
\newsavebox{\negsplitmatchedtablebox}
\sbox{\negsplitmatchedtablebox}{%
\begin{tabular}{@{}l@{\hspace{4pt}}ccccccccc@{}}
\toprule
Scoring rule & \multicolumn{4}{c}{COCO MCQ (\%)} & \multicolumn{4}{c}{VOC MCQ (\%)} & Scoring \\
\cmidrule(lr){2-5}\cmidrule(lr){6-9}
 & Overall & Aff. & Neg. & Hyb. & Overall & Aff. & Neg. & Hyb. & time (ms) \\
\midrule
NegSplit & $78.61\!\pm\!2.00$ & $98.29\!\pm\!0.31$ & $65.00\!\pm\!4.20$ & $71.37\!\pm\!2.27$ & ${80.09\!\pm\!2.10}$ & ${99.67\!\pm\!0.18}$ & $67.55\!\pm\!4.04$ & ${86.04\!\pm\!1.21}$ & {0.31} \\
Generic correction & ${79.34\!\pm\!0.37}$ & ${98.36\!\pm\!0.41}$ & ${66.51\!\pm\!1.05}$ & ${72.06\!\pm\!1.57}$ & $79.87\!\pm\!1.18$ & $99.60\!\pm\!0.22$ & ${67.92\!\pm\!2.75}$ & $85.22\!\pm\!0.80$ & 28.32 \\
\bottomrule
\end{tabular}}
\typeout{MATCHED RESULTS TABLE WIDTH: \the\wd\negsplitmatchedtablebox; LIMIT: \the\linewidth}
\ifdim\wd\negsplitmatchedtablebox>\linewidth
  \PackageError{negsplitresults}{Matched table exceeds text width}{Reduce column spacing or font size.}
\fi
\usebox{\negsplitmatchedtablebox}
\endgroup
\end{table*}

\subsection{RQ2: Structured versus Generic Pairwise Correction}
\label{sec:scoring-tradeoff}
NegSplit adjusts the matching score using a gated penalty for sufficiently high similarity to a learned exclusion vector. We compare this rule with a small neural network that predicts a correction directly from the image and caption features (we name it ,,Generic Pairwise Correction'' and refer to it as GPC). The network can raise or lower the matching score, but it must run for every image--caption pair. RQ2 asks whether this approach improves accuracy enough to justify the additional computation. We replace the exclusion projection and penalty with this MLP, leaving the rest of the adapter architecture unchanged. The alternative score is
\begin{equation}
\label{eq:generic-score}
\begin{aligned}
s_{\mathrm{gen}}(I,T)&=v_I^\top e_{\mathrm{match}}(T)\\
&\quad+p(T)f_\theta\!\left([c(T);v_I;v_I\odot e_{\mathrm{match}}(T)]\right),
\end{aligned}
\end{equation}
where $f_\theta$ is a two-layer MLP.
This comparison isolates the effect of the candidate-scoring architecture under matched training conditions. Both alternatives use the same frozen representations and jointly optimized matching objectives, but they differ in whether the correction follows an explicit exclusion-based formulation or an unconstrained pairwise neural function.

Table~\ref{tab:structured-vs-generic} presents the results of NegSplit and GCP alternative. As we can observe, mean MCQ accuracy differs by less than one percentage point on both datasets. The generic scorer has higher mean accuracy on COCO, while NegSplit is slightly higher on VOC. Affirmative accuracy is close on both datasets; the generic scorer has higher negative-question means on both, while hybrid differences favor different scorers across datasets. These close MCQ means do not establish statistical equivalence.

\begin{figure}[t]
\centering
\includegraphics[width=\linewidth]{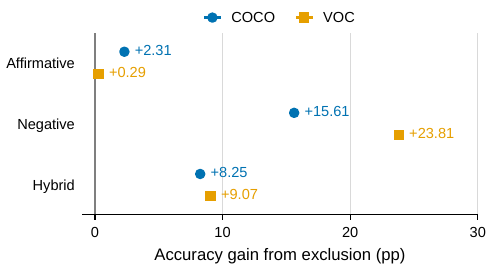}
\caption{\textbf{Exclusion primarily improves negative and hybrid matching.}
MCQ accuracy with exclusion minus accuracy with the penalty disabled, in percentage points. Positive values favor exclusion.}
\label{fig:exclusion-effect}
\end{figure}

We report candidate-scoring time excluding the frozen CLIP encoding stage shared by both approaches. Over 20 measurements, median scoring time is 0.31 ms for NegSplit and 28.32 ms for the GCP, corresponding to approximately $92\times$ faster candidate scoring. The comparison covers 160 queries against 5,000 cached images.
The computational advantage comes from avoiding an MLP evaluation for every image--caption pair. NegSplit computes its adapter outputs once per caption, then scores each candidate using two inner products.
Overall, NegSplit achieves competitive MCQ accuracy with substantially lower candidate-scoring cost, at a modest reduction in negated-retrieval recall.

\subsection{RQ3: Exclusion beyond Matching Correction}
\label{sec:exclusion-contribution}
\label{sec:ablations}
The matching branch is trained to represent the full caption, including any requirements about what is absent. RQ3 asks whether the exclusion penalty improves decisions beyond this learned representation.

As we can observe in Figure~\ref{fig:exclusion-effect}, the largest gains from the exclusion penalty occur on negative questions, where applying exclusion raises accuracy by 15.61 percentage points on COCO and 23.81 on VOC. On hybrid questions, the gains are 8.25 points on COCO and 9.07 on VOC. Affirmative accuracy increases by smaller amounts: 2.31 points on COCO and 0.29 on VOC. Affirmative accuracy is already near ceiling with the penalty disabled, leaving less room for improvement.
Overall, exclusion adds substantial gains in negative and hybrid caption selection beyond the learned matching score with smaller effects on affirmative questions. The larger gains on negative and hybrid questions suggest that the penalty helps distinguish descriptions involving absence.

\section{Conclusion}
\label{sec:conclusion}
We introduced NegSplit, a compact method that jointly learns matching and exclusion representations from frozen CLIP features and combines them through a gated, thresholded exclusion score. The exclusion vector is trained through matching objectives without a predefined embedding target naming the excluded concept. All adapter outputs are computed once per caption, allowing the same score to serve multiple-choice matching and retrieval with two inner products per candidate. NegSplit achieves the highest reported mean overall accuracy among the methods in Table~\ref{tab:main-results} on COCO and VOC NegBench multiple-choice matching. A controlled comparison with a pairwise MLP demonstrates the value of this scoring design: close mean accuracy at substantially lower scoring cost over cached embeddings.

\textbf{Limitations:} Our evaluation of NegSplit uses CLIP ViT-B/32 and COCO-derived training with templated negations and heuristic absence labels. Transfer to other backbones and more complex negation remains open. Moreover, our results support a task-dependent advantage in caption discrimination rather than uniform superiority in retrieval.

\section*{LLM Usage Statement}
Large language models were used to assist with manuscript writing and editing, coding, and research activities. The authors retain full responsibility for the final manuscript, code, experimental results, and scientific conclusions.

{
    \small
    \bibliographystyle{ieeenat_fullname}
    \bibliography{main_cor}
}

\clearpage
\setcounter{page}{1}
\renewcommand{\thepage}{S\arabic{page}}
\hypersetup{pageanchor=true}
\maketitlesupplementary
\appendix
\raggedbottom
\renewcommand{\dbltopfraction}{0.9}
\renewcommand{\textfraction}{0.05}
\setcounter{table}{0}
\setcounter{figure}{0}
\setcounter{equation}{0}
\renewcommand{\thetable}{S\arabic{table}}
\renewcommand{\thefigure}{S\arabic{figure}}
\renewcommand{\theequation}{S\arabic{equation}}
\renewcommand{\theHtable}{supp.\arabic{table}}
\renewcommand{\theHfigure}{supp.\arabic{figure}}
\renewcommand{\theHequation}{supp.\arabic{equation}}
This supplementary material provides additional evaluations and implementation details for NegSplit. Section~\ref{supp:sec:comparisons} examines training data and scoring choices. Section~\ref{supp:sec:component-ablations} evaluates individual scoring components through inference-time interventions. Section~\ref{supp:sec:scope} analyzes wording. Section~\ref{supp:sec:cost} reports computational cost. Section~\ref{supp:sec:implementation} describes data generation and implementation. Section~\ref{supp:sec:representation} examines category transfer and the learned exclusion representation.

\section{Additional Comparisons}
\label{supp:sec:comparisons}

We first test the main paper's comparisons under a shared training dataset, a different training source and an alternative scoring architecture. We then report the broader retrieval results.

\subsection{PeakPatch trained on the same dataset}
\label{supp:sec:peakpatch-same-data}
We test whether the MCQ advantage persists when PeakPatch uses the same training dataset. We train PeakPatch on NegSplit's dataset and evaluate both models with the same code. Table~\ref{supp:tab:peakpatch-data} includes the released PeakPatch checkpoint for reference. The NegSplit results are reused from the main paper; only PeakPatch is retrained for this comparison.

The source dataset and evaluator are shared, while the objectives, activation functions and training settings remain method-specific. Section~\ref{supp:sec:peakpatch-protocol} gives the full training protocol.

\begin{table}[H]
\centering
\caption{\textbf{PeakPatch adaptation to the NegSplit dataset.} PP denotes PeakPatch. Results are percentages; $\pm$ denotes standard deviation over four training seeds.}
\label{supp:tab:peakpatch-data}
\footnotesize\setlength{\tabcolsep}{2pt}
\begin{tabular}{@{}lrrrr@{}}
\toprule
& CLIP & PP & PP & NegSplit\\
Metric & & released & our data & our data\\
\midrule
COCO MCQ &39.26&74.33&\pmv{69.11}{0.48}&\pmv{78.61}{2.00}\\
\quad Affirmative &69.14&98.08&\pmv{99.67}{0.02}&\pmv{98.29}{0.31}\\
\quad Negative &6.84&63.21&\pmv{51.46}{1.15}&\pmv{65.00}{4.20}\\
\quad Hybrid &39.21&60.69&\pmv{54.66}{0.46}&\pmv{71.37}{2.27}\\
VOC MCQ &38.72&65.47&\pmv{68.93}{0.36}&\pmv{80.09}{2.10}\\
\quad Affirmative &82.55&99.71&\pmv{99.82}{0.14}&\pmv{99.67}{0.18}\\
\quad Negative &3.35&57.90&\pmv{49.72}{1.43}&\pmv{67.55}{4.04}\\
\quad Hybrid &58.98&62.21&\pmv{77.76}{1.36}&\pmv{86.04}{1.21}\\
CC-Neg &65.34&93.02&\pmv{75.71}{2.32}&\pmv{87.20}{1.42}\\
\midrule
COCO t2i R@5 &54.77&56.95&\pmv{65.64}{0.12}&\pmv{63.84}{0.39}\\
COCO negated t2i R@5 &47.93&51.45&\pmv{56.79}{0.17}&\pmv{57.10}{0.93}\\
Flickr30K t2i R@1 &58.76&59.98&\pmv{65.45}{0.20}&\pmv{64.34}{0.30}\\
\bottomrule
\end{tabular}
\end{table}

On the same training dataset, NegSplit achieves higher mean overall, negative and hybrid MCQ accuracy, as well as higher CC-Neg accuracy. Retrained PeakPatch performs better on affirmative MCQ and ordinary retrieval, while mean negated-retrieval performance is similar. These retrieval comparisons concern retrained PeakPatch; the released checkpoint is reported separately in the same table.

\subsection{Training-source transfer from CC-Neg}
\label{supp:sec:ccneg-transfer}
We test whether NegSplit's gains extend to training data drawn from a different source. We train NegSplit on data constructed from the CC-Neg training split~\citep{singh2025conclip}, using the same architecture and objectives. We retain our MCQ and true-negation generation procedures and use CC-Neg's false-negation captions. Section~\ref{supp:sec:ccneg-data} describes filtering and checkpoint selection. Table~\ref{supp:tab:ccneg-transfer} compares results over four training seeds with the COCO-trained reference, frozen CLIP and released CoN-CLIP.

\begin{table}[H]
\centering
\caption{\textbf{Training-source transfer.} Accuracy or recall in percent; NegSplit entries are mean $\pm$ SD over 4 seeds. CLIP and CoN-CLIP are the shared-evaluator references; CoN-CLIP was trained on CC-Neg. The CC-Neg variant uses a filtered subset and our generated supervision. Higher is better for every metric.}
\label{supp:tab:ccneg-transfer}
\footnotesize\setlength{\tabcolsep}{1.3pt}
\begin{tabular}{@{}lrrrr@{}}
\toprule
& CLIP & CoN-CLIP & NegSplit & NegSplit\\
Metric & & CC-Neg & COCO & CC-Neg\\
\midrule
COCO MCQ &39.26&23.91&\pmv{78.61}{2.00}&\pmv{59.38}{1.18}\\
\quad Affirmative &69.14&14.42&\pmv{98.29}{0.31}&\pmv{77.28}{3.08}\\
\quad Negative &6.84&33.64&\pmv{65.00}{4.20}&\pmv{43.24}{2.81}\\
\quad Hybrid &39.21&24.45&\pmv{71.37}{2.27}&\pmv{56.31}{2.85}\\
VOC MCQ &38.72&38.14&\pmv{80.09}{2.10}&\pmv{63.62}{3.30}\\
\quad Affirmative &82.55&24.63&\pmv{99.67}{0.18}&\pmv{90.98}{1.70}\\
\quad Negative &3.35&23.01&\pmv{67.55}{4.04}&\pmv{46.57}{3.18}\\
\quad Hybrid &58.98&56.69&\pmv{86.04}{1.21}&\pmv{71.48}{4.74}\\
CC-Neg &65.34&99.65&\pmv{87.20}{1.42}&\pmv{98.96}{0.29}\\
\midrule
COCO t2i R@5 &54.77&55.72&\pmv{63.84}{0.39}&\pmv{57.57}{0.16}\\
COCO negated t2i R@5 &47.93&51.18&\pmv{57.10}{0.93}&\pmv{49.64}{0.60}\\
Flickr30K t2i R@1 &58.76&60.14&\pmv{64.34}{0.30}&\pmv{59.91}{0.28}
\\
\bottomrule
\end{tabular}
\end{table}

CC-Neg-trained NegSplit achieves higher mean NegBench COCO and VOC MCQ accuracy than frozen CLIP and CoN-CLIP, showing that gains on these benchmarks also occur without training on COCO images. Its CC-Neg accuracy increases from 87.20\% to 98.96\%, approaching CoN-CLIP's 99.65\%. Relative to CoN-CLIP, it performs better on ordinary COCO retrieval but worse on negated retrieval and Flickr30K.

Relative to COCO training, CC-Neg training reduces COCO and VOC MCQ accuracy by 19.23 and 16.47 percentage points. Source images, data volume, label source and false-negation construction all change, so the comparison does not isolate the effect of image domain. The comparison with CoN-CLIP also differs in encoder adaptation: CoN-CLIP updates the full encoder, whereas NegSplit trains only the adapter on a filtered subset. It is noteworthy that NegSplit's hyperparameters were not tuned for CC-Neg.

\subsection{Structured versus generic pairwise scoring}
\label{supp:sec:generic}
We examine the accuracy--cost tradeoff between structured exclusion and a generic pairwise scorer. For RQ2, we replace NegSplit's exclusion projection and learned scalars with a generic pairwise correction (GPC) MLP, retaining the layer mixture, attention, gate and matching correction. The generic score is Eq.~\eqref{eq:generic-score}; its MLP is
\[
2048\!\to\!128\!\to\!1\quad(\mathrm{Linear}\to\mathrm{GELU}\to\mathrm{Linear}).
\]
Its final layer is initialized to zero. The common components contain 1,314,819 parameters; the structured branch has 262,146 and the generic branch 262,401. Training data order, objectives, budget and checkpoint-selection rule are matched across four paired seeds. Section~\ref{supp:sec:architecture} specifies initialization: the generic correction starts at zero, whereas the structured score can initially contain a nonzero exclusion penalty.

Table~\ref{supp:tab:generic} complements the main-paper MCQ comparison. The generic model has higher mean negated-retrieval scores, while structured exclusion has higher mean CC-Neg accuracy. Together with the main-paper MCQ results, this comparison characterizes an accuracy--cost trade-off under the tested training recipe.  Timing is reported in Section~\ref{supp:sec:cost}.

\begin{table}[H]
\centering
\caption{\textbf{Additional results for structured and generic scoring.} Percentages, mean $\pm$ SD over four paired seeds. The last column reports the paired difference (generic minus structured) in percentage points. }
\label{supp:tab:generic}
\footnotesize\setlength{\tabcolsep}{2pt}
\begin{tabular}{@{}lrrr@{}}
\toprule
Metric & Structured & Generic & Difference\\
\midrule
COCO MCQ & \pmv{78.61}{2.00} & \pmv{79.34}{0.37} & \pmv{+0.74}{1.73}\\
VOC MCQ & \pmv{80.09}{2.10} & \pmv{79.87}{1.18} & \pmv{-0.22}{2.27}\\
COCO t2i R@1 & \pmv{37.05}{0.41} & \pmv{37.34}{0.31} & \pmv{+0.29}{0.35}\\
COCO t2i R@5 & \pmv{63.84}{0.39} & \pmv{64.09}{0.35} & \pmv{+0.24}{0.38}\\
COCO i2t R@1 & \pmv{54.58}{0.55} & \pmv{54.50}{0.28} & \pmv{-0.08}{0.58}\\
COCO i2t R@5 & \pmv{79.08}{0.26} & \pmv{79.43}{0.46} & \pmv{+0.34}{0.62}\\
COCO negated t2i R@1 & \pmv{31.27}{0.83} & \pmv{32.10}{0.67} & \pmv{+0.83}{0.73}\\
COCO negated t2i R@5 & \pmv{57.10}{0.93} & \pmv{58.39}{0.84} & \pmv{+1.29}{1.00}\\
COCO negated i2t R@1 & \pmv{43.68}{0.91} & \pmv{45.02}{0.36} & \pmv{+1.34}{1.06}\\
COCO negated i2t R@5 & \pmv{69.74}{1.09} & \pmv{71.48}{0.48} & \pmv{+1.74}{1.56}\\
CC-Neg & \pmv{87.20}{1.42} & \pmv{84.17}{0.74} & \pmv{-3.03}{0.70}\\
Flickr30K t2i R@1 & \pmv{64.34}{0.30} & \pmv{64.65}{0.42} & \pmv{+0.31}{0.36}\\
Flickr30K i2t R@1 & \pmv{80.73}{0.43} & \pmv{80.67}{0.38} & \pmv{-0.05}{0.71}
\\
\bottomrule
\end{tabular}
\end{table}

\clearpage
\begingroup
\renewcommand{\supptodo}[2][]{\par\smallskip\noindent{\color{blue}\textbf{TODO #1:} #2}\par\smallskip}
\section{Component Ablations at Inference}
\label{supp:sec:component-ablations}
We evaluate four ablations changing one component at a time. The evaluation data and all learned parameters remain fixed.

\paragraph{Interventions.}
We disable the matching correction MLP, disable the exclusion penalty ($\beta=0$), set the exclusion threshold to zero ($\tau=0$), or force the gate open ($p=1$). Setting $\tau=0$ retains the rectified penalty. Forcing $p=1$ affects both the matching correction and exclusion term, as in Eq.~\eqref{eq:score}. Tables~\ref{supp:tab:component-matching} and~\ref{supp:tab:component-gating} report paired differences, computed as the intervened score minus the full-model score for each seed. Positive values indicate improvement. The range is the minimum and maximum across four seeds, not a confidence interval.

\begin{table}[H]
\captionsetup{font={small}}
\centering
\caption{\textbf{Matching correction and exclusion penalty.} Changes in accuracy or recall, in percentage points, averaged over four paired seeds. Each panel disables only the named component.}
\label{supp:tab:component-matching}
\footnotesize\setlength{\tabcolsep}{3pt}
\textbf{(a) Matching correction MLP disabled}\\[3pt]
\begin{tabular}{@{}lrr@{}}
\toprule
Metric & Mean $\Delta$ & Seed range\\
\midrule
COCO MCQ &$-30.85$&$[-32.79,\,-28.80]$\\
COCO affirmative &$-18.16$&$[-18.85,\,-17.67]$\\
COCO negative &$-54.49$&$[-56.36,\,-49.84]$\\
COCO hybrid &$-21.71$&$[-24.95,\,-18.24]$\\
VOC MCQ &$-32.01$&$[-33.63,\,-29.87]$\\
VOC negative &$-55.41$&$[-58.04,\,-51.63]$\\
CC-Neg &$-9.60$&$[-11.37,\,-7.24]$\\
COCO t2i R@1 &$-6.78$&$[-7.16,\,-6.29]$\\
COCO neg. t2i R@5 &$-8.95$&$[-9.80,\,-7.95]$\\
COCO neg. i2t R@1 &$+0.57$&$[-0.16,\,+1.46]$\\
Flickr30K t2i R@1 &$-5.66$&$[-6.08,\,-5.50]$\\
\bottomrule
\end{tabular}
\\[7pt]
\textbf{(b) Exclusion penalty disabled ($\beta=0$)}\\[3pt]
\begin{tabular}{@{}lrr@{}}
\toprule
Metric & Mean $\Delta$ & Seed range\\
\midrule
COCO MCQ &$-8.56$&$[-9.54,\,-6.71]$\\
COCO affirmative &$-2.19$&$[-2.51,\,-1.82]$\\
COCO negative &$-15.88$&$[-18.98,\,-11.60]$\\
COCO hybrid &$-8.20$&$[-9.59,\,-6.41]$\\
VOC MCQ &$-14.26$&$[-15.86,\,-12.82]$\\
VOC negative &$-23.92$&$[-27.11,\,-20.84]$\\
CC-Neg &$-4.32$&$[-5.05,\,-3.59]$\\
COCO t2i R@1 &$+0.03$&$[-0.01,\,+0.07]$\\
COCO neg. t2i R@5 &$+1.09$&$[+0.67,\,+1.54]$\\
COCO neg. i2t R@1 &$+2.01$&$[+1.48,\,+2.80]$\\
Flickr30K t2i R@1 &$+0.10$&$[+0.04,\,+0.14]$\\
\bottomrule
\end{tabular}
\end{table}

\begin{table}[H]
\captionsetup{font={small}}
\centering
\caption{\textbf{Threshold and gate interventions.} Mean changes in percentage points and minimum--maximum ranges across four paired seeds. Threshold and gate changes are evaluated separately.}
\label{supp:tab:component-gating}
\footnotesize\setlength{\tabcolsep}{3pt}
\textbf{(a) Exclusion threshold set to $\tau=0$}\\[3pt]
\begin{tabular}{@{}lrr@{}}
\toprule
Metric & Mean $\Delta$ & Seed range\\
\midrule
COCO MCQ &$-33.27$&$[-34.49,\,-32.40]$\\
COCO affirmative &$+0.62$&$[+0.39,\,+0.79]$\\
COCO negative &$-53.25$&$[-56.31,\,-50.11]$\\
COCO hybrid &$-48.92$&$[-50.00,\,-46.52]$\\
VOC MCQ &$-47.06$&$[-48.72,\,-45.44]$\\
VOC negative &$-55.76$&$[-56.72,\,-54.64]$\\
CC-Neg &$+9.16$&$[+7.65,\,+10.42]$\\
COCO t2i R@1 &$-0.16$&$[-0.25,\,-0.01]$\\
COCO neg. t2i R@5 &$-5.38$&$[-6.23,\,-4.20]$\\
COCO neg. i2t R@1 &$-10.77$&$[-11.82,\,-9.08]$\\
Flickr30K t2i R@1 &$-0.16$&$[-0.36,\,-0.02]$\\
\bottomrule
\end{tabular}
\\[7pt]
\textbf{(b) Negation gate forced open ($p=1$)}\\[3pt]
\begin{tabular}{@{}lrr@{}}
\toprule
Metric & Mean $\Delta$ & Seed range\\
\midrule
COCO MCQ &$+1.53$&$[+0.54,\,+3.52]$\\
COCO affirmative &$-11.45$&$[-14.52,\,-8.61]$\\
COCO negative &$+10.99$&$[+8.07,\,+14.55]$\\
COCO hybrid &$+5.86$&$[+4.08,\,+8.05]$\\
VOC MCQ &$+8.57$&$[+6.78,\,+11.41]$\\
VOC negative &$+16.15$&$[+14.05,\,+20.51]$\\
CC-Neg &$-72.04$&$[-74.94,\,-67.46]$\\
COCO t2i R@1 &$-20.40$&$[-21.48,\,-18.82]$\\
COCO neg. t2i R@5 &$-0.49$&$[-1.07,\,-0.22]$\\
COCO neg. i2t R@1 &$-0.75$&$[-1.58,\,-0.38]$\\
Flickr30K t2i R@1 &$-29.94$&$[-31.18,\,-28.24]$\\
\bottomrule
\end{tabular}
\end{table}

\paragraph{Matching and exclusion.}
Removing the matching correction lowers negative MCQ accuracy by more than 49 points on every seed on both datasets. Removing the exclusion penalty also consistently reduces MCQ accuracy and CC-Neg discrimination, while improving the reported negated-retrieval metrics.

\paragraph{Threshold and gate.}
Setting $\tau=0$ sharply reduces negative and hybrid MCQ accuracy, but improves CC-Neg on every seed. Forcing $p=1$ raises overall MCQ accuracy on both datasets, while lowering affirmative COCO MCQ accuracy, CC-Neg and ordinary retrieval on every seed. Thus, the learned gate and threshold balance performance across tasks; neither setting uniformly maximizes every metric.

\endgroup

\begingroup
\section{Robustness to Wording and Training Variation}
\label{supp:sec:scope}

We analyze sentence-form overlap on evaluation images disjoint from adapter-training images (Section~\ref{supp:sec:data}). We normalize sentences by replacing concept names from the training vocabulary and benchmark categories, including optional articles and plurals, with a placeholder, then lowercasing and collapsing whitespace. A question receives the label \emph{Match} if its normalized correct option matches a normalized training sentence, and \emph{No match} otherwise. These labels describe shared wording patterns, not whether an evaluation example was used for training.

Table~\ref{supp:tab:wording} reports both groups over four NegSplit seeds, covering all 5,914 COCO and 5,031 VOC questions. Weighting subgroup accuracies by question count reproduces the overall CLIP and NegSplit results in the main table.

\begin{table}[H]
\centering
\caption{\textbf{MCQ accuracy by sentence-form match.} Match/No match indicates whether the normalized correct-option form occurs in the training descriptions. MCQ accuracy (\%); NegSplit reports mean $\pm$ sample SD over four seeds. Gain is the mean difference from CLIP in percentage points. }
\label{supp:tab:wording}
\footnotesize\setlength{\tabcolsep}{2pt}
\begin{tabular}{@{}llrrrr@{}}
\toprule
Dataset & Form match & Count & CLIP & NegSplit & Gain\\
\midrule
COCO & Match &1,502&44.34&\pmv{85.22}{1.00}&+40.88\\
 & No match &4,412&37.53&\pmv{76.35}{2.35}&+38.82\\
VOC & Match &1,195&41.42&\pmv{79.33}{1.62}&+37.91\\
 & No match &3,836&37.88&\pmv{80.33}{2.26}&+42.45\\
\bottomrule
\end{tabular}
\end{table}

NegSplit improves over CLIP in both groups, extending its gains beyond exact normalized training sentences.
\endgroup

\section{Computational Efficiency}
\label{supp:sec:cost}

\subsection{Workload and measurement protocol}
We measure image encoding, query processing and candidate scoring separately for galleries of 5,000, 25,000 and 50,000 entries. Each workload uses the same 160 queries. The base gallery contains 5,000 COCO val2017 images while the larger galleries repeat these images five or ten times. This construction tests computational scaling with gallery size.

Measurements use an NVIDIA GeForce RTX 4060 Laptop GPU (8 GB), an Intel Core i7-13650HX CPU and 32 GB RAM. CLIP, NegSplit and the generic pairwise correction (GPC) model share the same Hugging Face QuickGELU backbone in fp16. Images are encoded in batches of 250, and all 160 queries are in one batch. Each stage has one warm-up run followed by 20 timed repetitions, and we report medians. Query processing includes text encoding and the applicable adapter operations. Candidate scoring uses precomputed image and query representations and evaluates the full gallery-by-query score matrix.

\subsection{Cost across gallery sizes}
Table~\ref{supp:tab:runtime} separates the three stages under this shared implementation. NegSplit and GPC retain CLIP's image encoder, so their image-encoding times are shared. Query-processing times remain approximately constant because the queries and batch size are fixed, while candidate-scoring costs increase with gallery size.

\begin{table}[H]\captionsetup{font={small}}
\centering
\caption{\textbf{Runtime across gallery sizes.} Medians of 20 repetitions for 160 queries. Scoring covers 0.8, 4 and 8 million candidate pairs, respectively, using cached representations. Query and scoring times are in milliseconds; image encoding is in seconds. }
\label{supp:tab:runtime}
\footnotesize\setlength{\tabcolsep}{5pt}
\textbf{(a) Candidate scoring (ms)}\\[3pt]
\begin{tabular}{@{}lrrr@{}}
\toprule
Method & 5k & 25k & 50k\\
\midrule
CLIP &0.14&0.57&1.03\\
NegSplit &0.31&1.48&3.49\\
GPC &28.32&145.64&287.77\\
\bottomrule
\end{tabular}\\[7pt]
\textbf{(b) Query processing (ms)}\\[3pt]
\begin{tabular}{@{}lrrr@{}}
\toprule
Method & 5k & 25k & 50k\\
\midrule
CLIP &58.57&58.21&58.31\\
NegSplit &61.35&61.08&61.15\\
GPC &61.46&61.13&61.17\\
\bottomrule
\end{tabular}\\[7pt]
\textbf{(c) Image encoding (s)}\\[3pt]
\begin{tabular}{@{}lrrr@{}}
\toprule
Methods & 5k & 25k & 50k\\
\midrule
All three &2.410&12.08&24.19\\
\bottomrule
\end{tabular}
\end{table}

NegSplit's candidate scoring is approximately $92\times$, $98\times$ and $82\times$ faster than GPC at 5k, 25k and 50k entries, respectively.

\section{Data and Implementation}
\label{supp:sec:implementation}

\subsection{Training-data generation}
\label{supp:sec:data}
For each retained COCO train2017 image, we generate two training rows from its object annotations and five captions. Each row contains an original caption, a true-negation caption, a false-negation caption and four MCQ options. Both negated contrastive captions preserve the original caption's context. The generation scheme balances correct MCQ answers across affirmative, negative and hybrid types; half of the affirmative-answer questions name two present objects.

\paragraph{Object sampling and labels.}
For each category, we retain the 25 categories that most frequently co-occur with it. We sample absent categories from these neighbors of annotated objects, excluding categories annotated as present. Present categories are sampled directly from the image annotations. A true-negation caption denies a sampled absent category; a false-negation caption denies a present category. These labels use annotation absence as a proxy for visual absence. Table~\ref{supp:tab:data-example} illustrates the generated fields and labels.

\begin{table}[H]
\centering
\caption{\textbf{One generated training row.} The example uses an image with a bowl and without an annotated cup. The original caption is preserved, while the generated fields create matching and discrimination supervision. ``True'' and ``false'' refer to the generation labels.}
\label{supp:tab:data-example}
\footnotesize
\begin{tabularx}{\linewidth}{@{}p{0.19\linewidth}Xp{0.09\linewidth}@{}}
\toprule
Field & Description & Label\\
\midrule
Original caption & A meal is presented in brightly colored plastic trays. & True\\
True negation & There is no cup in the frame. A meal is presented in brightly colored plastic trays. & True\\
False negation & With no bowl around, a meal is presented in brightly colored plastic trays. & False\\
MCQ correct & There is no cup in the frame. & True\\
MCQ distractor 1 & A cup is present in the frame. & False\\
MCQ distractor 2 & There is no bowl in the frame. & False\\
MCQ distractor 3 & This scene includes a cup; however, there is no bowl. & False\\
\bottomrule
\end{tabularx}
\end{table}

\paragraph{Language variation.}
The generator combines five subjects (\emph{this image}, \emph{the image}, \emph{this scene}, \emph{the scene}, \emph{the frame}), seven affirmative verbs (\emph{features}, \emph{shows}, \emph{depicts}, \emph{includes}, \emph{displays}, \emph{captures}, \emph{has}) and 13 negation forms. Examples include ``there is no X in the scene,'' ``not a single X is visible,'' ``an X is absent'' and ``the frame is free of any X.'' Five constructions attach negation to an original caption; seven combine affirmative and negated objects in hybrid descriptions.

\paragraph{Actions and attributes.}
In 21.25\% of rows, the generator introduces action or attribute negation instead of object negation. It draws actions from a dictionary of 50 verbs, treating an action as absent when none of the image's five captions mentions it. A dictionary of 19 colors and materials is used only for false-negation descriptions. It is noteworthy that non-mention in captions is an imperfect proxy for absence, and verb extraction can omit required complements.

\paragraph{Splits and supervision.}
Of the 117,266 retained images, 116,276 yield 232,552 training rows; the remaining 990 yield 1,980 validation rows. Validation uses held-out templates, such as ``The photo lacks a cup,'' and held-out action words. NegBench COCO test images come from val2017. Development of the recipe was informed by benchmark error patterns, including two-object affirmative MCQ and action/attribute negation. Object annotations determine labels and distractors, and the gate receives a binary negation label. No loss directly aligns $\eneg$ with the embedding of the excluded object's name.

\paragraph{CC-Neg training variant.}
\label{supp:sec:ccneg-data}
For the experiment in Section~\ref{supp:sec:ccneg-transfer}, we reserve the last 40,000 CC-Neg records for testing. From the remaining 188,246 records, we remove 292 whose image SHA-256 matches a test image, leaving 187,954 before further filtering. Object labels come from Google Vision tags mapped to Open Images bounding-box classes through Knowledge Graph identifiers. We retain classes present in at least 50 images and exclude ``Human ...'' body-part classes, yielding 327 classes. Images without a retained class are discarded. The tags provide imperfect labels for object presence.

Each retained image supplies one CC3M caption and one generated row. Original, true-negation and MCQ fields use our generator; the false-negation field uses CC-Neg's \texttt{negative-prompt}, with commas removed, and its \texttt{sop\_chosen\_object}. A row is rejected if the sampled absent object is an image tag, an ancestor or descendant of a tag in the Open Images hierarchy, or a word in the caption. This filter removes detectable conflicts but cannot verify that all remaining absence labels are correct.

The resulting 90,333 rows include 1,410 validation rows from 2,000 images sampled for validation with seed 0, leaving 88,923 training rows. Across the retained rows, correct MCQ answers comprise 30,153 affirmative, 30,137 negative and 30,043 hybrid descriptions. The architecture, losses and configured hyperparameters follow the COCO recipe. Validation MCQ is evaluated on the CC-Neg-derived split.

\subsection{PeakPatch training protocol}
\label{supp:sec:peakpatch-protocol}
We use PeakPatch's ECN/SCN modules and losses~\citep{lu2026peakpatch}, with ten epochs, batch size 1,024, AdamW, weight decay 0.01, cosine scheduling and gradient-norm clipping at 1.0. SCN uses a learning rate of $10^{-4}$ and ECN one tenth of that value. ECN reads layers 8 and 6; SCN reads layers 7 and 12, with corrections bounded by 0.2. ECN receives an affirmative caption and its true-negation counterpart; SCN receives the four MCQ options. The separate false-negation caption in NegSplit's contrastive objective is not used by PeakPatch.

For retrained PeakPatch, we use QuickGELU and select the checkpoint with the highest validation MCQ accuracy. The released checkpoint uses GELU. This comparison holds the source dataset and evaluator fixed, while retaining each method's objectives and training settings.

\subsection{Model specification and initialization}
\label{supp:sec:architecture}
Both CLIP ViT-B/32 encoders remain frozen. The adapter reads token sequences of shape $77\times512$ from layers 6 and 8, combines them with learned mixture weights, and applies a trainable copy of CLIP's final LayerNorm. Attention uses a learned $512\times512$ key matrix and a 512-dimensional query, masking padding after the end-of-text (EOT) token. Concatenating the pooled representation with the mixed EOT feature yields a 1,024-dimensional context.

The gate is a $1024\to256\to1$ MLP with GELU and a final sigmoid. The matching correction is $1024\to512\to512$, with LayerNorm and GELU between the linear layers. The $512\times512$ exclusion projection is initialized from CLIP's text projection. Table~\ref{supp:tab:parameters} accounts for all trainable parameters; the score is Eq.~\eqref{eq:score}.

Linear layers use PyTorch's default initialization except where specified. The matching MLP's final weights and bias start at zero, the gate's final bias at $-4$, and layer-mixing logits at zero. The pooling query starts from small random values. LayerNorm and projection copies start from CLIP weights. The scoring scalars start at $\beta=0.5$ and $\tau=0.2$, with $\beta=\exp(b)$ during optimization. The initial matching embedding therefore equals CLIP's embedding, but the full score can already differ because of the exclusion penalty.

\begin{table}[H]
\centering
\caption{\textbf{Trainable parameter accounting for NegSplit.} Counts follow the components used in the controlled comparison. The generic alternative replaces the final two rows with a 262,401-parameter pairwise MLP. Frozen CLIP parameters are excluded.}
\label{supp:tab:parameters}
\footnotesize
\begin{tabular}{@{}lr@{}}
\toprule
Component & Parameters\\
\midrule
LayerNorm copy &1,024\\
Pooling key matrix &262,144\\
Pooling query &512\\
Matching correction MLP &788,480\\
Negation gate &262,657\\
Layer-mixture logits &2\\
\midrule
Exclusion projection &262,144\\
Exclusion strength and threshold &2\\
\midrule
Total &1,576,965\\
\bottomrule
\end{tabular}
\end{table}

\subsection{Objectives and batch construction}
\label{supp:sec:losses}
Each training batch has $B=256$ rows, with seven text entries per row. Pair scores are multiplied by a fixed factor of 100 before the matching softmax losses. The total objective is
\begin{equation}
\mathcal{L}=\mathcal{L}_{\mathrm{NCE}}+\mathcal{L}_{\mathrm{MCQ}}+0.5\mathcal{L}_{p}.
\label{supp:eq:total-loss}
\end{equation}

\paragraph{Contrastive matching.}
\label{supp:sec:contrastive-labels}
The image-to-text score matrix contains $B$ images and the $3B$ entries $\{T_i^o,T_i^t,T_i^f\}_{i=1}^B$. Define $z_{ij}^u=100s(I_i,T_j^u)$ for $u\in\{o,t,f\}$. The original-caption and true-negation losses are
\begin{align}
\mathcal{L}_{I\to o}&=-\frac{1}{B}\sum_i\log\frac{\exp z_{ii}^o}{\sum_{(j,u)\ne(i,t)}\exp z_{ij}^u},\\
\mathcal{L}_{I\to t}&=-\frac{1}{B}\sum_i\log\frac{\exp z_{ii}^t}{\sum_{(j,u)\ne(i,o)}\exp z_{ij}^u}.
\end{align}
Each loss excludes the other known-positive text entry from the same row. Text-to-image matching uses the original and true-negation captions:
\begin{align}
\mathcal{L}_{T\to I}&=-\frac{1}{2B}\sum_i\sum_{u\in\{o,t\}}\log\frac{\exp z_{ii}^u}{\sum_j\exp z_{ji}^u},\\
\mathcal{L}_{\mathrm{NCE}}&=\frac{\mathcal{L}_{I\to o}+\mathcal{L}_{I\to t}+\mathcal{L}_{T\to I}}{3}.
\end{align}
These losses identify the assigned pair rather than all semantically compatible pairs. A description may match several images, and compatible or identical descriptions at other batch indices compete with the target. Repeated images can create the same ambiguity in text-to-image matching. The objective specifies no additional mask for semantic equivalence.

\paragraph{Multiple-choice discrimination and gate supervision.}
For four MCQ options $Q_{ik}$ and correct-option index $k_i$, the MCQ objective is
\begin{equation}
\mathcal{L}_{\mathrm{MCQ}}=-\frac{1}{B}\sum_i\log\frac{\exp(100s(I_i,Q_{ik_i}))}{\sum_{k=1}^{4}\exp(100s(I_i,Q_{ik}))}.
\end{equation}
The gate uses binary cross-entropy over all $7B$ text entries, with target one when the generator records a negated concept and zero otherwise. The matching objectives train the shared features and both scoring branches through the final score; the gate loss adds explicit supervision for linguistic negation.

\subsection{Optimization and checkpoint selection}
\label{supp:sec:training}
We train with AdamW for four epochs using batches of 256 rows, gradient-norm clipping at 1.0 and $\epsilon=10^{-8}$. The configured Adam coefficients are $(0.9,0.999)$; OneCycle varies the first coefficient between 0.85 and 0.95. Table~\ref{supp:tab:configuration} lists the learning-rate and weight-decay groups. The schedule uses 5\% warm-up, cosine annealing, and initial/final divisors of 25 and $10^4$. For the COCO-trained reference, the recorded update count is 908 per epoch.

\begin{table}[H]
\centering
\caption{\textbf{Optimization groups.} Listed learning rates follow the supplied training configuration. Seeds are 0, 1, 2 and 3.}
\label{supp:tab:configuration}
\footnotesize\setlength{\tabcolsep}{4pt}
\begin{tabular}{@{}lrr@{}}
\toprule
Parameters & Learning rate & Weight decay\\
\midrule
Network weights &$2\times10^{-4}$&0.01\\
CLIP LayerNorm/projection copies &$5\times10^{-5}$&0\\
$b$, $\tau$, layer-mixing logits &$5\times10^{-3}$&0\\
\bottomrule
\end{tabular}
\end{table}

We select the eligible checkpoint with the highest validation MCQ accuracy. The generic scorer uses the same rule.

The reported NegSplit training time is approximately one hour on an NVIDIA GeForce RTX 4060. The timing configuration is given in Section~\ref{supp:sec:cost}.

\begingroup
\renewcommand{\supptodo}[2][]{\par\smallskip\noindent{\color{blue}\textbf{TODO #1:} #2}\par\smallskip}
\section{Contribution and Transfer of Explicit Exclusion}
\label{supp:sec:representation}
We examine transfer when category names are withheld from adapter training, then analyze the learned exclusion representation. Section~\ref{supp:sec:component-ablations} separately evaluates the contributions of individual components at inference.

\subsection{Transfer beyond the adaptation vocabulary}
\label{supp:sec:exclusion-transfer}
We train NegSplit and a variant with $\beta=0$ throughout training and evaluation on each of two category-holdout splits, using four seeds per variant. Each split withholds ten COCO category names; the two sets are disjoint and exclude ``person.'' The holdout protocol filters training and validation rows containing the selected names, including plurals, in any sentence. This tests transfer beyond the adapter's training vocabulary: frozen CLIP may already represent these concepts.

Table~\ref{supp:tab:exclusion-transfer} reports MCQ accuracy on questions about the withheld categories, together with controls on the remaining questions and CC-Neg. For ``There is no X in this image,'' AUC measures whether images without an annotation for X receive higher scores than images annotated with X. The evaluation uses COCO val2017 images.

\begin{table}[H]
\captionsetup{font={small}}
\centering
\caption{\textbf{Exclusion improves category transfer in both holdout splits.} Each model is trained from scratch on the corresponding filtered data, with four seeds. Values are mean $\pm$ SD. \textit{No penalty} fixes $\beta=0$ during training and evaluation. $\Delta$ is NegSplit minus \textit{No penalty}.}
\label{supp:tab:exclusion-transfer}
\footnotesize\setlength{\tabcolsep}{2pt}
\textbf{(a) Category set 1}\\[3pt]
\begin{tabular}{@{}lrrr@{}}
\toprule
Metric & NegSplit & No penalty & $\Delta$\\
\midrule
Held-out neg. MCQ &\pmv{33.83}{3.73}&\pmv{22.74}{4.85}&$+11.09$\\
Held-out hybrid MCQ &\pmv{66.67}{2.89}&\pmv{49.39}{4.11}&$+17.28$\\
Held-out no-X AUC &\pmv{71.98}{1.33}&\pmv{55.90}{0.60}&$+16.08$\\
Held-out aff. MCQ &\pmv{97.42}{0.52}&\pmv{95.94}{0.67}&$+1.48$\\
Retained no-X AUC &\pmv{89.67}{0.63}&\pmv{89.39}{0.85}&$+0.28$\\
Remaining MCQ &\pmv{79.44}{0.98}&\pmv{79.65}{0.17}&$-0.21$\\
CC-Neg &\pmv{88.05}{1.50}&\pmv{86.41}{1.53}&$+1.64$\\
\bottomrule
\end{tabular}\\[7pt]
\textbf{(b) Category set 2}\\[3pt]
\begin{tabular}{@{}lrrr@{}}
\toprule
Metric & NegSplit & No penalty & $\Delta$\\
\midrule
Held-out neg. MCQ &\pmv{49.16}{3.40}&\pmv{43.05}{3.01}&$+6.11$\\
Held-out hybrid MCQ &\pmv{54.51}{1.91}&\pmv{48.28}{1.42}&$+6.23$\\
Held-out no-X AUC &\pmv{69.65}{0.95}&\pmv{61.28}{1.55}&$+8.38$\\
Held-out aff. MCQ &\pmv{97.03}{0.09}&\pmv{96.51}{0.41}&$+0.52$\\
Retained no-X AUC &\pmv{88.88}{0.84}&\pmv{88.41}{0.72}&$+0.47$\\
Remaining MCQ &\pmv{80.29}{1.10}&\pmv{79.72}{0.71}&$+0.57$\\
CC-Neg &\pmv{87.22}{1.04}&\pmv{85.76}{0.98}&$+1.46$\\
\bottomrule
\end{tabular}
\end{table}

Exclusion improves held-out negative and hybrid MCQ accuracy and no-X AUC in both splits. In the second split, all three gains hold on every paired seed; the AUC gain ranges from 6.10 to 10.86 points. The smaller effects on retained-category AUC and remaining-question accuracy indicate that the advantage is concentrated in the withheld-category evaluation. As a control, models trained with all category names achieve no-X AUCs of 89.26 (NegSplit) and 89.82 (No penalty) on the second set. The transfer advantage varies with the selected categories, and held-out performance remains imperfect; these results support a benefit under the tested adaptation protocol rather than unrestricted concept generalization.

\subsection{What the exclusion representation captures}
\label{supp:sec:concept-identification}
We compare $\eneg(T)$ with CLIP embeddings of ``a photo of a [object]'' for the 80 COCO or 20 VOC classes. A prediction is correct when the nearest class matches the negated-object label. The reference is the original CLIP caption embedding. We evaluate distinct MCQ option sentences and NegBench COCO retrieval captions. The exclusion representation receives no direct target embedding naming the excluded concept.

A rule associates object names with negation expressions in the same clause; captions without a unique identified object are omitted. Figure~\ref{supp:fig:concept} shows that the exclusion representation frequently identifies the excluded object even in hybrid and retrieval captions containing competing content. Single-object captions provide a control, on which the original CLIP representation also frequently identifies the object. This is agreement with extracted concept labels.

\begin{figure*}[!t]
\captionsetup{font={small}}
\centering
\includegraphics[width=\linewidth]{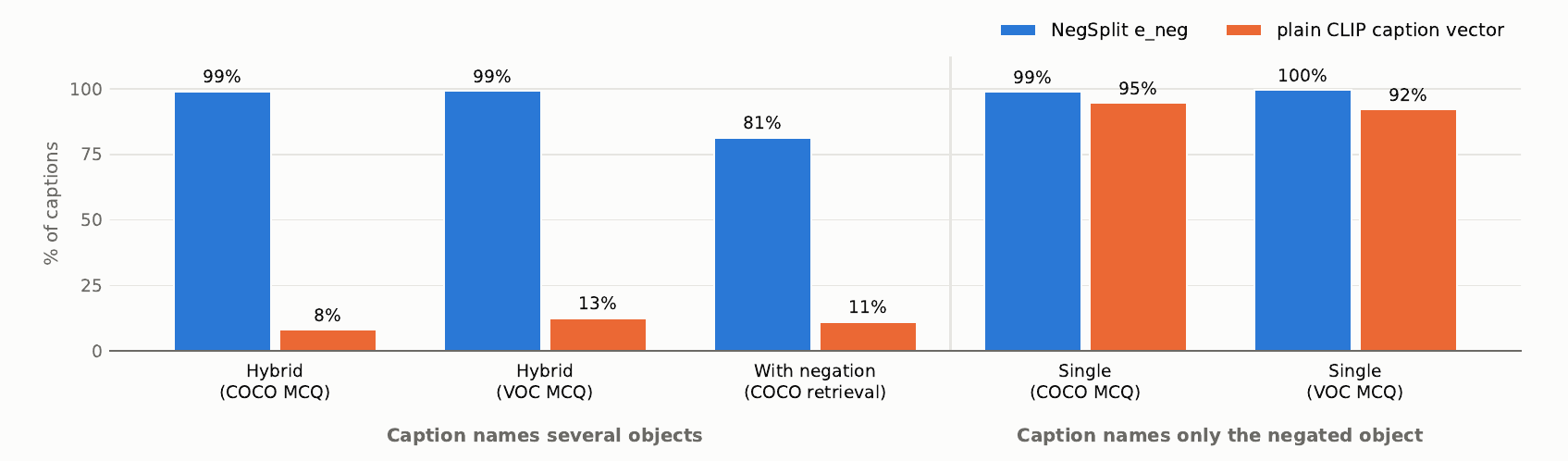}
\caption{\textbf{Excluded-concept identification among benchmark object names.} Hybrid and retrieval captions require distinguishing excluded from other mentioned content; single-object captions provide a control. Values are rounded aggregate accuracies on eligible captions.}
\label{supp:fig:concept}
\end{figure*}

\paragraph{Attention and gating.}
\label{supp:sec:attention}
Table~\ref{supp:tab:attention-gate} describes two supporting diagnostics. Attention localization counts a hit when the highest-weight token lies within the excluded object's span, including multi-token names. It describes where pooling reads contextual information, not a causal token attribution. Gate rates use $p>0.5$ only for this diagnostic; inference uses continuous $p$. The gate receives binary negation supervision, so its activation rates measure learned linguistic discrimination rather than an independently discovered negation concept.

\begin{table}[H]
\captionsetup{font={small}}
\centering
\caption{\textbf{Attention and gate diagnostics.} Attention values are rounded summaries without per-seed uncertainty. Gate values are mean $\pm$ SD over 4 seeds. Attention requires a uniquely labeled excluded object while gate rates also include affirmative captions.}
\label{supp:tab:attention-gate}
\footnotesize
\textbf{(a) Highest-attention token lies in the object span}\\[4pt]
\begin{tabular}{@{}llr@{}}
\toprule
Dataset & Caption type & Hits (\%)\\
\midrule
COCO MCQ & Single-object negative &65\\
COCO MCQ & Hybrid &88\\
VOC MCQ & Single-object negative &73\\
VOC MCQ & Hybrid &91\\
COCO retrieval & Negated &91\\
\bottomrule
\end{tabular}\\[8pt]
\textbf{(b) Captions with $p>0.5$}\\[4pt]
\begin{tabular}{@{}llr@{}}
\toprule
Dataset & Caption type & Fraction (\%)\\
\midrule
COCO MCQ & Affirmative &\pmv{2.42}{0.32}\\
 & Single-object negative &\pmv{99.26}{0.30}\\
 & Hybrid &\pmv{99.99}{0.01}\\
VOC MCQ & Affirmative &\pmv{3.90}{0.70}\\
 & Single-object negative &\pmv{99.31}{0.63}\\
 & Hybrid &\pmv{99.98}{0.02}\\
COCO retrieval & Affirmative &\pmv{0.43}{0.06}\\
 & Negated &\pmv{99.88}{0.03}\\
\bottomrule
\end{tabular}
\end{table}

\endgroup

\end{document}